\documentclass{article}

\usepackage{arxiv}

\usepackage[utf8]{inputenc} 
\usepackage[T1]{fontenc}    
\usepackage{hyperref}       
\usepackage{url}            
\usepackage{booktabs}       
\usepackage{amsfonts}       
\usepackage{nicefrac}       
\usepackage{microtype}      
\usepackage{lipsum}
\usepackage{graphicx}
\usepackage{multirow}
\usepackage{amsmath}
\usepackage{amssymb}
\usepackage{caption}
\graphicspath{ {./images/} }

\title{Now, Not Next: Current-Correctness Supervision for Adaptive Computation}

\author{%
\parbox{0.95\textwidth}{\centering
Yan Mu$^{1,2}$ \quad
Weixin Guan \quad
Fuchun Lin$^{2,3,*}$ \\[8pt]
{\small
$^{1}$School of Mathematics and Physics,
China University of Geosciences,
Wuhan 430074, China
}\\[5pt]
{\small
$^{2}$National Center for Magnetic Resonance in Wuhan, State 
Key Laboratory of Magnetic Resonance and Atomic 
and Molecular Physics, Wuhan Institute of Physics 
and Mathematics, Innovation Academy for Precision 
Measurement Science and Technology, Chinese Academy of 
Sciences, Wuhan 430071, P.R. China
}\\[5pt]
{\small
$^{3}$University of Chinese Academy of Sciences, Beijing  
100049, P.R. China
}\\[8pt]
{\footnotesize
\texttt{yanmu@cug.edu.cn} \quad
\texttt{guanweixin19@mails.ucas.ac.cn}
}\\[4pt]
{\footnotesize
$^{*}$Corresponding author:
\texttt{fclin@wipm.ac.cn}
}
}%
}

\begin{document}
\maketitle

\begin{abstract}
Language models operating with fixed network depths or predefined reasoning budgets may expend additional computation even after obtaining correct answers. Adaptive stopping aims to improve the accuracy–latency trade-off, yet a fundamental question remains: does effective stopping require predicting the benefits of further computation? We systematically compare current-correctness and future-gain supervision across two computational dimensions: network depth in direct answering and generation length in chain-of-thought reasoning. Current-correctness-driven stopping improves the accuracy–latency trade-off, reducing latency by 38.45\% with only a 0.88-percentage-point accuracy loss relative to fixed 24-layer inference, and improving accuracy by 3.04 percentage points while reducing latency by an average of 26.73\% relative to fixed 64-token generation. Under approximately matched latency, current-correctness supervision generally outperforms future-gain supervision. Further analysis shows that although future-gain supervision captures potential correction opportunities, these estimates do not consistently translate into more effective stopping decisions. These findings demonstrate that effective adaptive stopping need not rely on explicit prediction of future computational gains, and that current answer correctness alone can provide an effective supervision signal.
\end{abstract}


\section{Introduction}

The inference performance of language models is closely tied to the amount of computation allocated, yet different inputs may require different amounts of computation~\cite{xin2020deebert,liu2020fastbert,zhou2020bert,schuster2022calm}. In direct-answering tasks, models typically produce predictions after computation through a fixed network depth, whereas in generative reasoning tasks, models reason by sequentially generating a chain of thought (CoT)~\cite{wei2022chainofthought}. However, for some inputs, models are already capable of producing correct answers at intermediate layers or after relatively short reasoning sequences~\cite{xin2020deebert,liu2020fastbert,zhou2020bert,schuster2022calm,elhoushi2024layerskip,liu2025answer,wu2025thought}. Further computation not only incurs additional inference costs but may also overturn initially correct predictions, a phenomenon related to overthinking~\cite{zhou2020bert,liu2025answer,yang2026dynamic,sun2026refrain,datta2026decide}. Rather than allocating a uniform computational budget to all inputs, dynamically determining when to stop based on intermediate model states offers a promising approach to improving the trade-off between prediction accuracy and inference efficiency.

Prior work has explored adaptive computation through intermediate-layer early exiting and early stopping in generative reasoning, leveraging prediction confidence, answer stability, or learned stopping signals to determine when to terminate computation~\cite{xin2020deebert,liu2020fastbert,zhou2020bert,schuster2022calm,elhoushi2024layerskip,zeng2024consistentee,liu2025answer,wu2025thought,yang2026dynamic,sun2026refrain,datta2026decide}. At its core, a stopping decision involves assessing the value of additional computation, yet this assessment can be based on different prediction targets: estimating the correctness of the current candidate answer or predicting the potential accuracy gains from further computation. Current correctness reflects the outcome of computation~\cite{liu2020fastbert,zhou2020bert,schuster2022calm,liu2025answer,wu2025thought,datta2026decide} performed thus far but does not directly characterize whether further computation will correct an erroneous prediction or overturn a correct one. In contrast, future gain is more directly aligned with the objective of stopping decisions, but its estimation depends on how well subsequent computational outcomes can be predicted from the current state. This raises the central question of our study: Is explicitly learning future computational gains necessary for effective adaptive stopping, or is estimating current answer correctness sufficient to achieve a competitive accuracy–latency trade-off?

To address this question, we propose an adaptive stopping method based on estimating the correctness of current candidate answers, unifying the dynamic control of network depth and generation length under a common stopping principle. Specifically, we obtain candidate answers at intermediate layers of direct-answering models and at predefined token checkpoints during generative CoT reasoning. A lightweight stopping predictor estimates the correctness of each candidate answer and determines whether to continue computation. Furthermore, by keeping the inference framework and stopping decision mechanism consistent, we systematically compare current-correctness and future-gain supervision to evaluate their effectiveness in achieving favorable accuracy–latency trade-offs.

Our main contributions are twofold:
\begin{itemize}
\item Adaptive stopping for improved accuracy–latency trade-offs. We demonstrate that dynamic computation allocation based on current-correctness supervision can reduce actual inference costs while maintaining or even improving prediction accuracy. Compared with fixed-depth inference, our method reduces measured GPU inference latency across all seven benchmarks while improving accuracy on six of them. Extending the same stopping principle to generative CoT reasoning further demonstrates its effectiveness in dynamically controlling generation length to improve the accuracy–latency trade-off.
\item Demonstrating that future-gain supervision is not necessary for effective adaptive stopping. Through controlled experiments, we systematically compare current-correctness and future-gain supervision, finding that more directly characterizing the potential value of additional computation does not necessarily yield a more effective stopping policy. Under approximately matched latency, current-correctness supervision generally outperforms future-gain supervision, while reweighting the benefits of correcting erroneous predictions against the risks of overturning correct ones yields no consistent improvements. These findings demonstrate that explicit prediction of future computational gains is not a prerequisite for effective adaptive stopping.
\end{itemize}

\section{Related Work}
\label{sec:related_work}

\paragraph{Adaptive Computation and Early Exiting}

Adaptive computation aims to allocate computational resources according to the requirements of individual inputs. This idea has been extensively studied in Transformer-based language models. DeeBERT introduced intermediate classifiers and used prediction entropy to determine whether an input could exit before reaching the final layer \cite{xin2020deebert}. FastBERT employed self-distillation to improve intermediate-layer predictions and enable adaptive inference \cite{liu2020fastbert}, while PABEE used the stability of intermediate predictions as its exit criterion \cite{zhou2020bert}.

More recent work has extended early exiting to large language models. Confident Adaptive Language Modeling (CALM) dynamically allocates network depth at individual generation steps using intermediate prediction confidence and calibrated exit thresholds \cite{schuster2022calm}. LayerSkip improves the quality of intermediate-layer predictions through layer dropout and shared early-exit training, and further combines early exiting with self-speculative decoding \cite{elhoushi2024layerskip}. ConsistentEE formulates early exiting as a reinforcement learning problem, using a policy network to determine whether an input should exit or continue computation \cite{zeng2024consistentee}. These approaches establish several ways to allocate network computation dynamically, using confidence, prediction consistency, or learned exit policies. Our work considers a related but different question: how the supervision target used to train the stopping decision affects the resulting accuracy--latency trade-off.

\paragraph{Adaptive Stopping in Chain-of-Thought Reasoning}

A related line of work reduces inference cost by controlling the length of chain-of-thought (CoT) generation. Unlike layer-wise early exiting, these methods determine when an ongoing reasoning process should terminate. Answer Convergence systematically studies the evolution of intermediate answers and explores stopping based on answer consistency, end-of-reasoning signals, and internal representations \cite{liu2025answer}. Thought Calibration uses lightweight probes over hidden representations to identify when novel reasoning begins to plateau, enabling adaptive termination of the reasoning process \cite{wu2025thought}. Dynamic Early Exit in Reasoning Models monitors intermediate trial answers and uses their confidence to determine when reasoning should terminate \cite{yang2026dynamic}. More recently, REFRAIN identifies reflective but redundant reasoning and adjusts stopping thresholds through a bandit-based controller \cite{sun2026refrain}. These studies demonstrate that reasoning length can be adapted using answer stability, confidence, internal representations, or reasoning-level redundancy.

\paragraph{Supervision Signals for Stopping Decisions}

Afzal et al. investigate whether the eventual success of a CoT process can be predicted from intermediate language model representations before generation is complete~\cite{afzal2025knowing}. Datta et al. further examine the evolution of intermediate answers and use answer stabilization to guide early termination~\cite{datta2026decide}. Existing approaches provide different signals for determining whether computation should continue. Answer Convergence explores supervised stopping based on internal activations, while Thought Calibration employs lightweight probes over hidden representations to identify the plateau of novel reasoning \cite{liu2025answer,wu2025thought}. Dynamic Early Exit in Reasoning Models further uses intermediate answer confidence to guide stopping decisions \cite{yang2026dynamic}. Although these methods demonstrate the utility of intermediate predictions and representations for adaptive stopping, they do not directly establish whether supervising the correctness of the current candidate answer is more effective than predicting the potential change in correctness induced by subsequent computation.

Our work examines this distinction through two supervision objectives. Current-correctness supervision uses the correctness label of the candidate answer available at the current checkpoint. Policy-conditioned future-gain supervision instead captures the change in correctness between the current candidate answer and the outcome obtained by executing a specified downstream stopping policy. Because this target depends on the downstream policy, we construct it through backward supervision from later checkpoints to earlier ones. We compare these objectives using matched checkpoint-specific feature inputs and lightweight stopping predictors in both network-depth early exiting and CoT generation-length control. This provides a controlled comparison of current-answer correctness and policy-conditioned future correctness changes as supervision signals for adaptive computation.

\section{Motivations and Observations}
\label{sec:others}
\subsection{Sequential Computation and Adaptive Stopping}
Language models are commonly deployed with a fixed inference budget, applying the same network depth or generation length to every input. However, different inputs may require different amounts of computation to obtain correct predictions. This motivates adaptive computation, in which the computational budget is allocated according to individual inputs rather than uniformly applied.

This problem arises in two forms. In direct-answer models, intermediate Transformer representations at selected layers can be used to produce candidate answers, allowing the model to exit before reaching its full network depth. In chain-of-thought (CoT) reasoning, candidate answers can be extracted from partially generated reasoning sequences at different token positions, allowing generation to terminate before reaching its maximum length. Both settings therefore provide intermediate checkpoints at which computation can be terminated or continued.

At each checkpoint, the model must decide whether to return its current prediction or invest in further computation. This decision requires a criterion for evaluating the current prediction and the potential value of continuing. We focus on two possible supervision objectives for this decision: the correctness of the current prediction and the potential change in correctness resulting from further computation.

\begin{figure}[htbp]
    \centering
    \includegraphics[width=\textwidth]{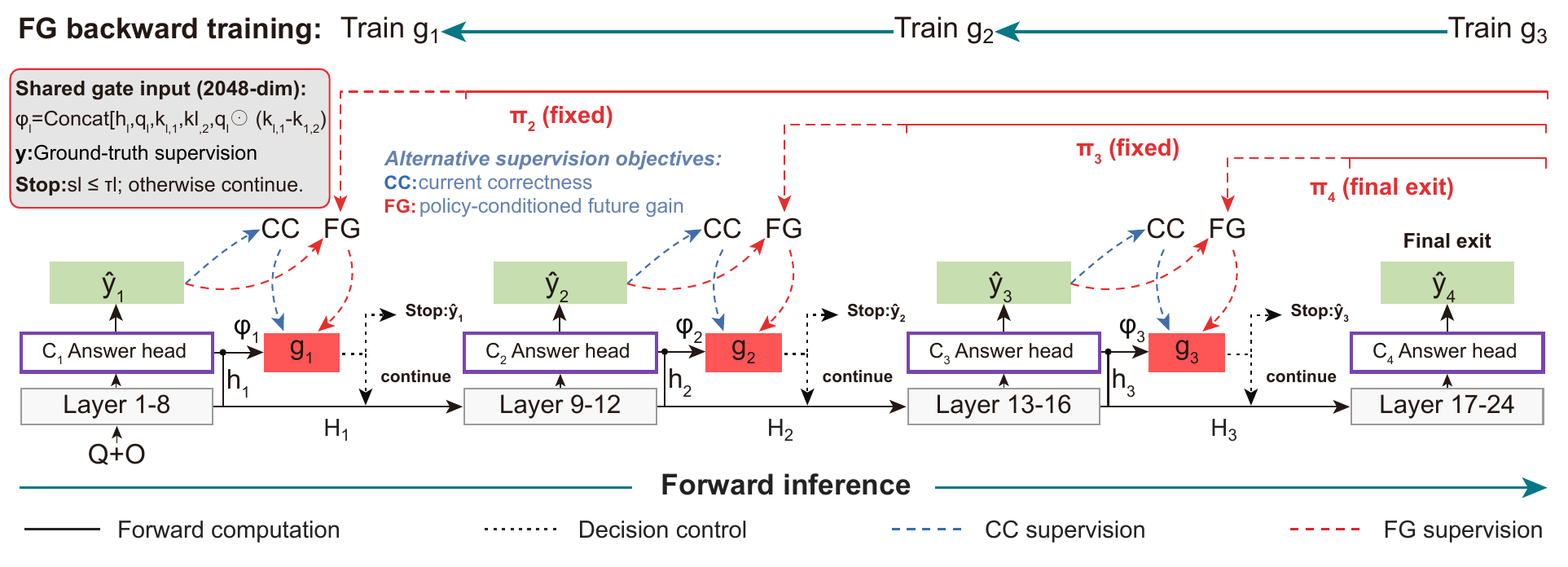}
    \caption{Overview of multi-checkpoint inference and backward training. At each intermediate checkpoint (layers 1--8, 9--12, and 13--16), an answer head outputs a candidate prediction $\hat{y}_i$, and a stopping head \(g_i\) uses features $\phi_i$ to decide whether to exit or continue. If no early exit is triggered, the final checkpoint (layers 17--24) returns the prediction without a stop decision. Stopping heads are trained with either current-correctness (CC) or policy-conditioned future-gain (FG) supervision. For FG, heads are trained in reverse order (from \(g_3\) to \(g_1\)), freezing the downstream policy $\pi_i$ and calibrated thresholds before building targets for the preceding checkpoint.}
    \label{fig1}
\end{figure}

\subsection{Current Correctness and Future Computational Gain}
At an intermediate checkpoint, the model has already produced a
candidate answer whose correctness can be evaluated against the
ground truth. Although this provides a direct measure of the current
prediction's quality, it does not indicate how its correctness may
change after executing the downstream stopping policy. Such changes
fall into three categories: error correction (incorrect-to-correct),
unchanged correctness (incorrect-to-incorrect or correct-to-correct),
and prediction degradation (correct-to-incorrect).

These possibilities motivate two distinct supervision objectives.
Current-correctness (CC) supervision learns whether the candidate
answer at the current checkpoint is correct. In contrast,
policy-conditioned future-gain (FG) supervision predicts the change
in correctness between the current prediction and the final prediction
obtained by executing the specified downstream policy. Thus, CC
evaluates the correctness of the available prediction, whereas FG
estimates how its correctness may change under further computation.

This distinction raises a further question: in an adaptive inference process, which subsequent prediction should serve as the reference for determining future gain? Figure~\ref{fig1} provides a flowchart of the inference process, illustrating the potential reference points.

\subsection{Policy Dependence of Future Computational Gains}

The reference prediction depends on the downstream stopping policy. Let $\pi_{>i}$ denote the stopping policy applied after checkpoint $i$, and let $\hat{y}_{i}^{\pi}$ denote the final prediction obtained by executing this policy. The future gain at checkpoint $i$ is determined by comparing
the correctness of the current prediction $\hat{y}_i$
with that of the final prediction
$\hat{y}^{\pi_{>i}}$.

Consequently, the same input and current prediction can yield different future-gain labels under different downstream policies. For example, a policy that terminates at an earlier checkpoint may retain an incorrect prediction, whereas one that continues further may correct it. Changing the computational budget or stopping thresholds can therefore alter the downstream policy and, in turn, the labels assigned to earlier checkpoints.

This dependence has a direct implication for training: the downstream policy must be established before future-gain labels can be constructed for an earlier checkpoint. We therefore adopt a backward training procedure, in which the stopping policy at a later checkpoint is first trained and fixed, and its resulting predictions are then used to construct supervision targets for the preceding checkpoint. This process proceeds toward progressively earlier checkpoints, ensuring that each future-gain label is defined with respect to an already established downstream policy.

\section{Methodology}
In this section, we systematically investigate this problem by comparing two different supervision mechanisms: current correctness supervision and policy-conditioned future-gain supervision. Specifically, we analyze these under two distinct computational paradigms: depth-adaptive early exit and CoT generation length control. Furthermore, we rigorously evaluate the trade-off between task accuracy and actual inference latency across both supervision strategies to provide comprehensive insights into their practical deployment.

\subsection{Multi-checkpoint Inference Settings}

\paragraph{Network-depth setting}
We use KEV-0.8B, a direct-answer model built on a
24-layer Qwen3.5-0.8B-Base backbone~\cite{palmer2026kev,qwen2026qwen35}. The model is
initialized with the released LoRA weights and
pointer-based answer head. Unlike autoregressive
language generation, it directly predicts probabilities
over candidate answers given the input question and
its options.

To obtain predictions at different network depths,
we introduce four exits at layers 8, 12, 16, and 24,
denoted by \(\mathcal{C}_{D}=\{8,12,16,24\}\). At each exit \(i\), the corresponding answer head
produces a probability distribution over candidate answers:
\begin{equation}
p_i(a\mid x), \qquad
\hat{y}_i=\arg\max_{a\in\mathcal{A}}p_i(a\mid x).
\end{equation}

We jointly fine-tune the LoRA parameters and all four
answer heads using 12,000 training samples for one epoch,
with a batch size of 64 and 188 parameter updates.
The final training checkpoint is used in subsequent
experiments. Each exit is supervised by the ground-truth answer using cross-entropy loss: 
\begin{equation}
\mathcal{L}_{\mathrm{ans}}
=
\frac{1}{|\mathcal{C}_{D}|}
\sum_{i\in\mathcal{C}_{D}}
\operatorname{CE}
\left(
p_i(\cdot\mid x),y
\right).
\end{equation}
During inference, the stopping policy evaluates the
information available at each checkpoint and either
returns the corresponding candidate answer or continues
computation to the next exit. The final exit at layer 24
is mandatory.

\paragraph{CoT setting.}
To examine adaptive stopping in autoregressive reasoning,
we use a frozen Qwen3-1.7B model~\cite{yang2025qwen3} and define four
generation checkpoints at 32, 64, 128, and 256 tokens: \(\mathcal{C}_{\mathrm{CoT}}=\{32,64,128,256\}\). We train a lightweight multiple-choice pointer head on labeled training questions while keeping the autoregressive generator frozen. This head is shared across all CoT checkpoints. After the generator processes the \(t\)-th token, the head projects its final-layer normalized hidden state into a query \(q_t\), and scores each provided option \(j\) via \(q_t^\top k_j/\sqrt{256}\), where \(k_j\) is projected from the mean of the final-layer normalized states of that option's text tokens during prompt prefill. The candidate answer is the option with the highest score, and the resulting option ranking is used to construct the stopping features. Crucially, the reader does not parse generated text: even at 32 tokens, it still outputs an option prediction, regardless of whether the reasoning is unfinished or a formatted answer is absent. Consequently, no examples are discarded due to formatting errors, and no additional tokens are generated solely to obtain a parseable answer.

The 32-, 64-, 128-, and 256-token checkpoints correspond to prefixes of the same sampled autoregressive trajectory for each question, whenever those lengths are reached. A fixed-budget policy reads the answer at its token limit or at the first end-of-sequence (EOS) token, whichever occurs first. Conversely, the adaptive policy can terminate at a nonterminal checkpoint (32, 64, or 128 tokens) and return that checkpoint's candidate. If it reaches EOS or the 256-token cap instead, it returns the pointer prediction from the state after processing the terminal token, bypassing the stopping head. No checkpoints beyond EOS are evaluated. 

\subsection{Current-Correctness Supervision}

At each checkpoint, the stopping head estimates whether the current candidate answer is correct. Given an input \(x\), its ground-truth label \(y\), and the prediction \(\hat{y}_i\) at checkpoint \(i\), we define the correctness label as
\begin{equation}
z_i^{\mathrm{CC}}=
\begin{cases}
0, & \text{if } \hat{y}_i\neq y,\\
2, & \text{if } \hat{y}_i=y.
\end{cases}
\end{equation}

\paragraph{Feature Construction.}
At checkpoint $i$, the pointer answer head projects the decision state $h_i$ to a query $q_i$ and each option representation to a key. Let $k_{i,1}$ and $k_{i,2}$ be the keys of the highest- and second-highest-scoring options at that checkpoint, respectively. The stopping head receives
\[
\phi_i = \operatorname{Concat}\!\left[
h_i,\ q_i,\ k_{i,1},\ k_{i,2},\
q_i \odot (k_{i,1}-k_{i,2})
\right],
\]
where $\odot$ is elementwise multiplication. The query, each key, and the interaction term each have 256 dimensions in both settings.

\textbf{Depth.} At layers 8, 12, and 16, $h_i$ is the 1,024-dimensional state of the \texttt{<decide>} token after applying the backbone's output normalization to layer $i$. Each option is represented by the normalized state of its closing \texttt{</opt>} token at the same layer. The layer-specific answer head projects these states, yielding a \(1,024+4\times256=2,048\)-dimensional stopping input, as shown in Figure~\ref{fig1}.

\textbf{CoT.} At nonterminal checkpoints of 32, 64, and 128 generated tokens, $h_i$ is the 2,048-dimensional final-layer normalized state of the most recently generated token, after the model consumes it. Each option representation is the mean of the final-layer normalized states of its text tokens during prompt prefill. These option representations are reused across decoding checkpoints. A shared pointer answer head projects the current token state and the option representations; the top two options are selected anew at each checkpoint. The stopping input is therefore \(2,048+4\times256=3,072\)-dimensional.

\textbf{Stopping Head.} We train a separate MLP at each nonterminal checkpoint. It standardizes each input coordinate using the mean and standard deviation from that checkpoint's training examples, flooring the standard deviation at \(0.05\). A biased linear layer maps the standardized input to 64 hidden units, followed by a GELU activation and a biased linear layer that produces three logits, with no dropout. Softmax over the three logits supplies the probabilities used by the stopping score. Thus, Depth and CoT share the stopping rule and MLP design, but not the input representations or learned weights. Neither setting uses future states, future predictions, or correctness labels as inputs at inference time. 

To maintain the identical output architecture as the future-gain predictor, the output space contains three classes: class 0 represents an incorrect prediction, class 2 represents a correct prediction, and class 1 is reserved as a dummy class without positive training labels. All three output logits participate in the softmax cross-entropy objective:
\begin{equation}
\mathcal{L}_{\mathrm{CC}}
=
-\frac{1}{N_i}\sum_{n=1}^{N_i}
\log p_\theta^{\mathrm{CC}}\bigl(z_{i,n}^{\mathrm{CC}}\mid\phi_{i,n}\bigr)
\end{equation} where \(N_i\) is the number of eligible training examples at checkpoint \(i\), and \(\phi_{i,n}\) is the feature vector for example \(n\) at that checkpoint. For CoT, an example is eligible if its sampled trajectory reaches \(i\) and the checkpoint is nonterminal.

The CC stopping score is defined as the predicted probability of the incorrect class minus that of the correct class:
\begin{equation}
s_i^{\mathrm{CC}}
=
p_{\theta}^{\mathrm{CC}}
\left(
z_i^{\mathrm{CC}}=0\mid\phi_i
\right)
-
p_{\theta}^{\mathrm{CC}}
\left(
z_i^{\mathrm{CC}}=2\mid\phi_i
\right)
\in [-1, 1].
\end{equation}

If \(s_i^{\mathrm{CC}}\) is below or equal to the calibrated threshold \(\tau_i\), the model terminates and returns the current candidate answer. Otherwise, it proceeds to the next checkpoint.

\subsection{Policy-Conditioned Future-Gain Supervision}

Following the policy dependence established in Section 3.3, we construct future-gain labels with respect to an explicitly specified downstream stopping policy. For checkpoint \(i\), let \(\pi_{>i}\) denote the already established downstream stopping policy, and let \(\hat{y}^{\pi_{>i}}\) denote the final prediction obtained by executing this policy. We define the correctness of the current and downstream predictions as
\begin{equation}
c_i
=
\mathbb{I}[\hat{y}_i=y],
\qquad
c_{>i}^{\pi}
=
\mathbb{I}[\hat{y}^{\pi_{>i}}=y].
\end{equation}

The future-gain label is then defined as the change in correctness:
\begin{equation}
\Delta_i^{\pi}
=
c_{>i}^{\pi}-c_i
\in\{-1,0,+1\}.
\end{equation}

This definition yields three possible outcomes:
\begin{equation}
\Delta_i^{\pi}=
\begin{cases}
+1, & \text{error correction},\\
0, & \text{correctness unchanged},\\
-1, & \text{prediction degradation}.
\end{cases}
\end{equation}
The unchanged category aggregates both incorrect-to-incorrect and correct-to-correct transitions, regardless of whether the predicted answer text itself changes. The future-gain stopping head shares the identical input features and three-output MLP architecture with the current-correctness predictor, and is trained via categorical cross-entropy to predict these three possible outcomes: 
\begin{equation}
\mathcal{L}_{\mathrm{FG}}
=
-\frac{1}{N_i}
\sum_{n=1}^{N_i}
\log
p_{\theta}^{\mathrm{FG}}
\left(
\Delta_{i,n}^{\pi}
\mid
\phi_{i,n}
\right).
\end{equation}
The predicted probabilities of error correction and prediction degradation are then combined to compute the model-predicted expected change in correctness:
\begin{equation}
s_i^{\mathrm{FG}}
=
\mathbb{E}_{p_{\theta}^{\mathrm{FG}}} \left[ \Delta_i^{\pi} \mid \phi_i \right]
=
p_{\theta}^{\mathrm{FG}}
\left(
\Delta_i^{\pi}=+1\mid\phi_i
\right)
-
p_{\theta}^{\mathrm{FG}}
\left(
\Delta_i^{\pi}=-1\mid\phi_i
\right)
\in [-1, 1].
\end{equation}
If \(s_i^{\mathrm{FG}}\) is below or equal to the calibrated threshold \(\tau_i\), the model returns the current prediction; otherwise, it continues computation. The fixed downstream policy determines the future-gain training targets and the outcome of continuation during threshold calibration. At inference time, the stopping head uses only current-checkpoint features, without access to future predictions or ground-truth labels.

\subsubsection{Backward training procedure}

Since future-gain labels depend on the downstream stopping policy, we train the stopping heads in reverse computational order. The final checkpoint is treated as a mandatory exit and requires no stopping head.

In the network-depth setting, we first use the layer-24 output as the terminal prediction to construct future-gain labels for training the layer-16 stopping head. Once trained, the layer-16 head is calibrated on the validation set, and both its parameters and threshold are frozen. We then execute the resulting downstream policy, consisting of the layer-16 stopping head and the mandatory layer-24 exit, to generate the reference predictions and construct labels for training the layer-12 stopping head. After calibrating and freezing the layer-12 head, we use the established layer-12 and layer-16 stopping heads, together with the final exit, to construct labels for the layer-8 stopping head.

The same procedure is used in the CoT setting, with stopping heads trained in the order of 128, 64, and 32 tokens, with a mandatory exit at EOS or the 256-token cap, whichever comes first. At each stage, the previously established downstream policy is executed to generate the labels for the current checkpoint. The newly trained stopping head and its calibrated threshold are then fixed before proceeding to the next earlier checkpoint.

This backward procedure defines each future-gain target with respect to a specific, frozen downstream policy. In contrast, current-correctness labels are determined independently at each checkpoint from the current prediction and ground-truth answer, without requiring downstream policy execution. Both approaches use the same checkpoint-specific features and stopping-head architecture, but differ in their supervision targets and label-construction procedures.

\subsection{Cost-aware Policy Calibration}
\label{sec:policy_calibration}
The stopping scores defined above determine whether computation should continue, while the corresponding thresholds control the computational budget allocated by the policy. We introduce a cost coefficient $\lambda$ to balance predictive accuracy against computational expenditure. For a complete stopping policy $\pi$, we define the validation objective as

\[
J_{\mathrm{val}}(\pi;\lambda)
=
\operatorname{Acc}_{V}(\pi)
-
\lambda C_{V}(\pi),
\]

where $\operatorname{Acc}_{V}(\pi)$ denotes the validation accuracy and $C_{V}(\pi)$ represents the normalized computational cost. Specifically, the cost is defined as

\[
C_V(\pi)=
\begin{cases}
\displaystyle
\frac{1}{|V|}
\sum_{x\in V}
\frac{d_\pi(x)}{24},
& \text{Depth},\\[12pt]
\displaystyle
\frac{1}{|V|}
\sum_{x\in V}
\frac{t_\pi(x)}{256},
& \text{CoT},
\end{cases}
\]

where $d_\pi(x)$ denotes the exit depth and $t_\pi(x)$ denotes the number of generated tokens. The denominators correspond to the maximum computational budgets in the respective settings.

For each value of the computational cost coefficient \(\lambda\), the stopping thresholds are calibrated to maximize the validation objective \(J_{\mathrm{val}}\). Calibration proceeds in reverse computational order, starting from the latest non-mandatory checkpoint. At each checkpoint, the downstream policy is held fixed while the current threshold is selected to maximize \(J_{\mathrm{val}}\). Once selected, the threshold is fixed before proceeding to the preceding checkpoint. If multiple thresholds yield the same validation objective, the one with lower computational cost is preferred.

The two supervision objectives interact differently with this calibration procedure. Under current-correctness (CC) supervision, the trained stopping-head parameters are independent of \(\lambda\) and can therefore be reused across different computational cost settings, with only thresholds recalibrated. Under future-gain (FG) supervision, however, the downstream stopping policy determines the training labels. Changing \(\lambda\) may therefore change the labels themselves, requiring the targets to be reconstructed and the stopping heads to be retrained. Importantly, \(\lambda\) controls the normalized computational cost during this policy calibration rather than directly optimizing measured GPU latency.

\section{Experimental Setting}

\paragraph{Training and Validation Sets.}
We constructed a mixed training set of 12,000 examples covering logical reasoning, mathematical problem solving, and text-based decision tasks. Of these, 6,000 examples were sampled equally from ProofWriter, RuleTaker, and MathQA, with 2,000 examples from each dataset~\cite{tafjord2021proofwriter,clark2020ruletaker,amini2019mathqa}. The remaining 6,000 examples were drawn from the KEV v7 training set~\cite{palmer2026kev}, with approximately balanced sampling across source categories. These tasks include sentiment classification, topic classification, natural language inference, question-type identification, Boolean question answering, and policy decision-making. All examples were converted into a common multiple-choice format.

We also constructed a mixed validation set of 900 examples (V900). It contains 150 examples each from ProofWriter, RuleTaker, and MathQA, together with 450 examples from the KEV v7 calibration split. The proportions of the different data sources are consistent with those of the training set. V900 is used exclusively for stopping-threshold calibration and policy selection.

\paragraph{Benchmarks.}
We evaluate the stopping policies on seven benchmarks covering structured decision-making, scientific question answering, and causal reasoning, including JEVBench~\cite{jevbench2026}, OpenDecisions~\cite{opendecisions2026}, ARC-Easy and ARC-Challenge~\cite{clark2018arc}, SciQ~\cite{welbl2017sciq}, OpenBookQA~\cite{mihaylov2018openbookqa}, and COPA~\cite{roemmele2011copa}. Their characteristics are summarized in Table~\ref{tab:benchmarks}.

\begin{table*}[t]
\centering
\caption{Overview of the evaluation benchmarks.}
\label{tab:benchmarks}
\small
\begin{tabular}{llrcl}
\hline
Benchmark & Task type & Examples & Choices & Information Type \\
\hline
JEVBench & Structured decision-making & 231 & Variable &
Contextual decision information \\

OpenDecisions & Structured decision-making & 2,352 & Variable &
Structured state and decision information \\

ARC-Easy & Scientific question answering & 2,376 & Variable &
Basic scientific knowledge \\

ARC-Challenge & Scientific reasoning & 1,172 & Variable &
Scientific concepts and reasoning \\

SciQ & Scientific question answering & 1,000 & 4 &
Scientific facts and concepts \\

OpenBookQA & Scientific commonsense reasoning & 500 & 4 &
Elementary science and commonsense knowledge \\

COPA & Causal reasoning & 100 & 2 &
Causal and commonsense relations \\
\hline
Total & & 7,731 & & \\
\hline
\end{tabular}
\end{table*}

\paragraph{Baselines.}
We evaluate our method against three categories of baselines: (i) Fixed-budget baselines: adopting fixed exit strategies at 8, 12, 16, and 24 layers in the Depth setting and a fixed generation budget in the CoT setting, to compare the accuracy-latency trade-off between adaptive stopping and a uniform computational budget; (ii) In both the Depth and CoT settings, we preserve the number of samples assigned to each exit layer or generation budget by the adaptive policy, while randomly permuting the correspondence between inputs and computational budgets. The expected accuracy is calculated from the predictions under the corresponding fixed budgets. Actual inference latency is measured separately using paired timing experiments; and (iii) Other adaptive methods: compare our method against a task-adapted ConsistentEE implementation~\cite{zeng2024consistentee} in the Depth setting to evaluate its performance relative to other stopping approaches.

\paragraph{Implementation details.}
Primary settings use \(\lambda=0.1\) (Depth) and \(\lambda=0.25\) (CoT, selected on V900 without test-set results), with the primary stopping heads trained for one epoch. To ensure a fair comparison, we search the same 101 threshold candidates (from \(-1\) to \(1\) in steps of \(0.02\)) on V900 at every nonterminal checkpoint; this grid covers both \([-1, 1]\) for the CC probability difference and FG net-gain score, and \([0, 1]\) for the RPS repair probability. For the CC--FG comparisons, we further expand the search space to evaluate \(\lambda\in\{0, 0.05, 0.1, 0.2, 0.4\}\) and candidate training durations of 1, 3, 5, and 7 epochs across seeds 11, 42, and 123. The backbone and answer heads remain frozen; only stopping heads are trained with AdamW ($10^{-3}$ learning rate, 0.01 weight decay, batch size 64, gradient clipping 1.0). CC and FG use the same architectures, features, and training examples. For each seed/objective/$\lambda$, thresholds are calibrated on V900 at each duration; the best validation-objective policy is selected (ties: lower average cost, then fewer epochs). CC parameters are reused across $\lambda$, whereas FG heads are retrained per $\lambda$ because their labels are policy-conditioned. Cost is normalized by 24 layers (Depth) or 256 tokens (CoT).

Latency was measured on a single NVIDIA RTX 4090 (batch size 1; BF16 backbone, FP32 heads) using synchronized wall-clock timing. CUDA synchronization was performed before timing and before reading elapsed time. For each benchmark, 100 questions were sampled without replacement (seed 18150). Within each setting and benchmark, questions and their order were shared across policies, seeds, and rounds; policy order was shuffled. Each policy received 20 untimed warm-ups per round. Latency was averaged over 100 questions and three rounds. Depth timing included input preparation, executed layers, and policy-invoked head evaluations and exit decisions; fixed-budget baselines did not execute stopping heads. CoT timing included input transfer, prefill, per-run KV-cache reset, token sampling, decoding, and policy-invoked head evaluations. One-time graph capture, cache-pool setup, model loading, tokenization, and host-side prompt construction were excluded.
\section{Results}

\subsection{Accuracy--Latency Trade-off}

\begin{figure}[!t]
    \centering
    \includegraphics[width=\textwidth]{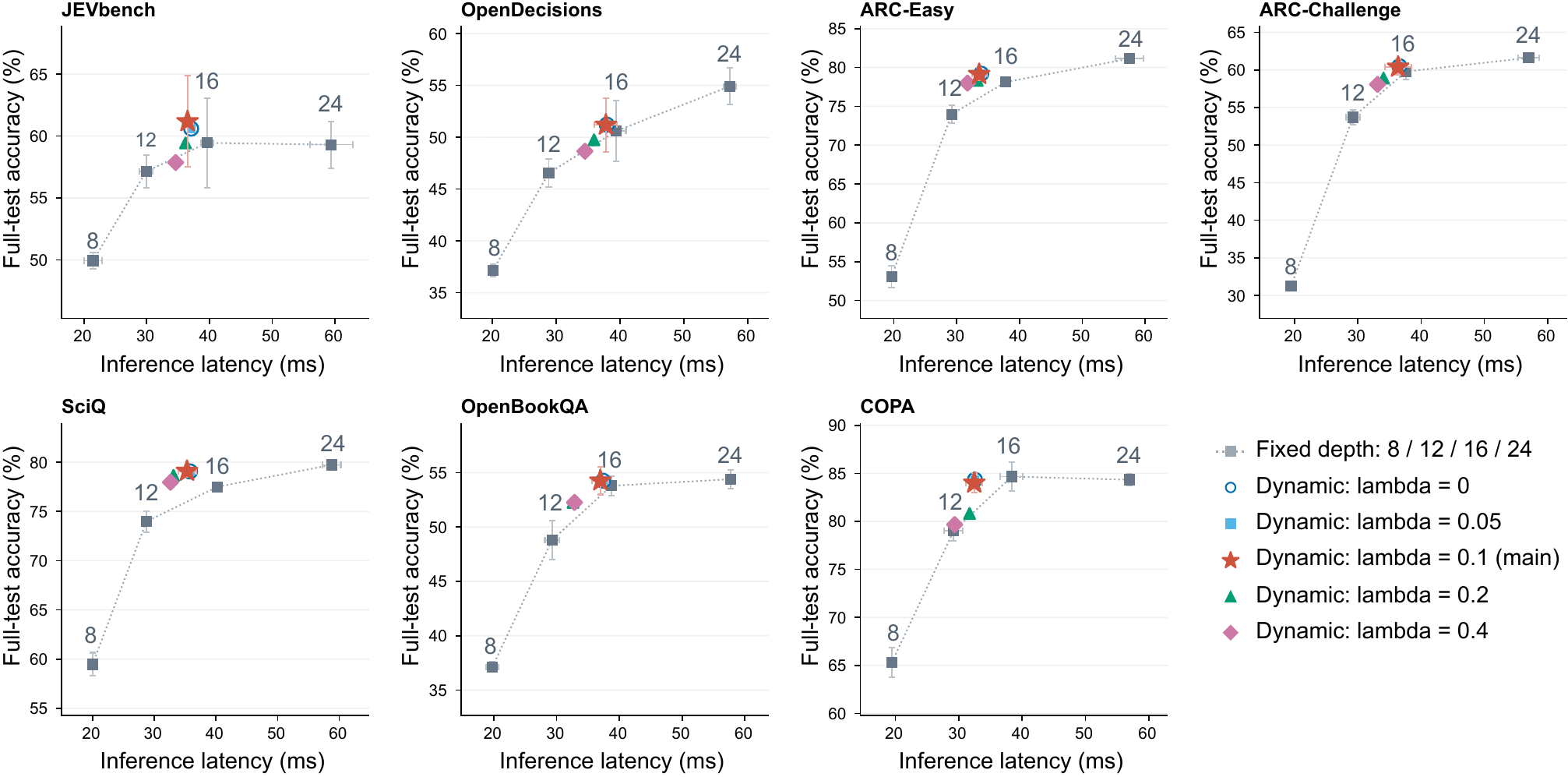}
    \caption{Accuracy--latency trade-offs of fixed-depth and adaptive inference across seven benchmarks. Each panel shows full-test accuracy versus single-query inference latency. Gray circles connected by dashed lines represent fixed-depth inference at 8, 12, 16, and 24 layers. Colored markers represent the proposed adaptive stopping method under different trade-off coefficients ($\lambda \in \{0, 0.05, 0.1, 0.2, 0.4\}$). The red star highlights the main setting ($\lambda=0.1$). Higher accuracy and lower latency indicate a more favorable trade-off.}
    \label{fig2}
\end{figure}

Figure~\ref{fig2} illustrates the accuracy--latency trade-off between adaptive stopping and fixed-depth inference across different computational cost weights. Increasing the fixed depth from 8 to 12 layers improved accuracy on all seven benchmarks. However, further increasing the depth did not yield consistent gains. For example, increasing the depth from 16 to 24 layers improved accuracy on OpenDecisions and ARC-Easy by 4.31 and 3.00 percentage points, respectively, whereas JEVBench showed a slight drop. This indicates that the benefit of additional computation is highly task-dependent, and uniformly increasing network depth does not necessarily improve predictive performance.

In contrast, adaptive stopping selects an exit point based on the current prediction state, allowing computation to vary across inputs. Under the main setting ($\lambda=0.1$), adaptive stopping reduced actual inference latency on all seven benchmarks compared with fixed 16-layer inference, while improving accuracy on six of them. The cross-task macro-average accuracy increased by 0.76 percentage points, with an 8.41\% reduction in average latency. Compared with fixed 24-layer inference, adaptive stopping reduced average latency by 38.45\%, with only a 0.88-percentage-point drop in macro-average accuracy. Notably, under the primary setting, the dynamic policy on JEVBench achieved 61.18\% accuracy at an average latency of 36.51 ms, outperforming both the fixed 16-layer and 24-layer models in accuracy and latency. On ARC-Easy, it traded a 2.01-percentage-point accuracy drop for a 41.67\% latency reduction relative to the 24-layer model. These results suggest that adaptive stopping not only eliminates unnecessary computation but also avoids the performance degradation caused by excessive depth on certain tasks.

To further evaluate our method, we compare it with a task-adapted ConsistentEE implementation, where \(\alpha\) represents a training-time per-layer computation penalty. We trained candidate models with \(\alpha\in\{0,0.001,0.005,0.01\}\) and selected the best coefficient on V900. Averaged across three seeds and seven benchmarks, ConsistentEE achieves 60.17\% accuracy at 46.55 ms under the 24-layer constraint (\(\alpha=0\)), whereas our method achieves 67.04\% accuracy at 35.57 ms---simultaneously improving accuracy by 6.87 percentage points and reducing latency by 23.59\%. Even under a tighter 16-layer constraint (\(\alpha=0.01\)), ConsistentEE achieves 60.61\% accuracy at 38.84 ms. Compared with this configuration, our method remains both more accurate (+6.43 percentage points) and faster ($-3.27$ ms). These results demonstrate that our method achieves a strictly more favorable accuracy--latency trade-off than the task-adapted ConsistentEE baseline.

The depth experiments show that adding computation layers does not always yield higher accuracy. Does this phenomenon also exist in generative inference?

\begin{table*}[t]
\centering
\caption{Accuracy and single-query latency of fixed-budget and adaptive generative inference across seven benchmarks. The left block reports accuracy, and the right block reports online latency. Bold indicates the best result, while underlining indicates the second-lowest latency. Macro Avg. denotes the unweighted average across benchmarks.}
\label{tab:cot_fixed}
\footnotesize
\setlength{\tabcolsep}{3pt}
\renewcommand{\arraystretch}{1.15}

\begin{tabular*}{\textwidth}{@{\extracolsep{\fill}}l*{10}{r}@{}}
\toprule

& \multicolumn{5}{c}{\textbf{Full-test accuracy (\%)}}
& \multicolumn{5}{c}{\textbf{Online latency (ms/question)}} \\

\cmidrule(lr){2-6}
\cmidrule(lr){7-11}

\textbf{Benchmark}
& 32 & 64 & 128 & 256 & \textbf{Adaptive CC}
& 32 & 64 & 128 & 256 & \textbf{Adaptive CC} \\

\midrule

JEVBench
& 41.99 & 40.98 & 41.13 & \textbf{44.30} & 43.00
& \textbf{279.25} & 527.85 & 932.17 & 1764.05 & \underline{333.52} \\

OpenDecisions
& 37.23 & 37.22 & 37.29 & \textbf{38.66} & 37.84
& \textbf{254.36} & 486.68 & 836.88 & 1631.75 & \underline{328.13} \\

ARC-Easy
& 52.74 & 51.35 & 51.61 & 51.59 & \textbf{55.40}
& \textbf{232.62} & 444.67 & 722.51 & 1427.99 & \underline{326.48} \\

ARC-Challenge
& 44.68 & 43.63 & 43.71 & 42.86 & \textbf{47.24}
& \textbf{232.56} & 444.85 & 722.85 & 1428.66 & \underline{327.76} \\

SciQ
& 53.67 & 51.83 & 51.90 & 53.00 & \textbf{57.43}
& \textbf{232.43} & 444.50 & 722.94 & 1428.52 & \underline{312.99} \\

OpenBookQA
& 34.47 & 35.00 & \textbf{38.53} & 37.13 & 36.40
& \textbf{232.52} & 444.57 & 722.92 & 1428.41 & \underline{337.78} \\

COPA
& \textbf{71.67} & 66.33 & 69.00 & 67.33 & 70.33
& \textbf{232.24} & 444.26 & 722.65 & 1423.10 & \underline{394.59} \\

\midrule

\textbf{Macro Avg.}
& 48.06 & 46.62 & 47.60 & 47.84 & \textbf{49.66}
& \textbf{242.28} & 462.48 & 768.99 & 1504.64 & \underline{337.32} \\

\bottomrule
\end{tabular*}
\end{table*}

\begin{table*}[t]
\centering
\small
\caption{Random allocation randomly assigns budgets to inputs while preserving the exact exit-budget distribution of the Adaptive CC policy. Accuracy is calculated as the expected accuracy under this distribution. To ensure a strictly controlled comparison, the latencies reported here are measured under a latency-matched condition (within 0.90\% for Depth and 0.16\% for CoT). Best results are shown in bold.}
\label{tab:random_allocation}

\setlength{\tabcolsep}{4pt}
\renewcommand{\arraystretch}{1.15}

\begin{tabular*}{\textwidth}{@{\extracolsep{\fill}}llrrrrr@{}}
\toprule
\multirow{2}{*}{\textbf{Benchmark}} & \multirow{2}{*}{\textbf{Setting}} 
& \multicolumn{2}{c}{\textbf{Accuracy (\%)}} 
& \textbf{Gain (pp)} 
& \multicolumn{2}{c}{\textbf{Latency (ms/question)}} \\
\cmidrule(lr){3-4} \cmidrule(lr){6-7}
& & \textbf{Random} & \textbf{Adaptive CC} 
& & \textbf{Random} & \textbf{Adaptive CC} \\
\midrule
\multirow{2}{*}{JEVBench}
& Depth & 57.97 & \textbf{61.18} & +3.21 & 28.93 & 28.97 \\
& CoT   & \textbf{43.25} & 42.33 & $-0.91$ & 333.50 & 333.50 \\

\addlinespace[3pt]
\multirow{2}{*}{OpenDecisions}
& Depth & 49.44 & \textbf{51.19} & +1.75 & 30.27 & 30.31 \\
& CoT   & 38.82 & \textbf{39.33} & +0.52 & 327.20 & 327.73 \\

\addlinespace[3pt]
\multirow{2}{*}{ARC-Easy}
& Depth & 75.66 & \textbf{79.12} & +3.46 & 27.76 & 28.01 \\
& CoT   & 56.55 & \textbf{59.33} & +2.79 & 326.16 & 326.43 \\

\addlinespace[3pt]
\multirow{2}{*}{ARC-Challenge}
& Depth & 57.28 & \textbf{60.38} & +3.10 & 30.26 & 30.48 \\
& CoT   & 44.03 & \textbf{48.33} & +4.30 & 327.93 & 327.60 \\

\addlinespace[3pt]
\multirow{2}{*}{SciQ}
& Depth & 75.61 & \textbf{79.10} & +3.49 & 28.59 & 28.52 \\
& CoT   & 55.41 & \textbf{58.00} & +2.59 & 312.72 & 312.59 \\

\addlinespace[3pt]
\multirow{2}{*}{OpenBookQA}
& Depth & 51.67 & \textbf{54.27} & +2.60 & 28.94 & 28.92 \\
& CoT   & 36.48 & \textbf{38.33} & +1.85 & 337.88 & 337.73 \\

\addlinespace[3pt]
\multirow{2}{*}{COPA}
& Depth & 80.56 & \textbf{84.00} & +3.44 & 26.54 & 26.53 \\
& CoT   & 69.14 & \textbf{70.33} & +1.19 & 394.47 & 394.46 \\

\bottomrule
\end{tabular*}

\vspace{3pt}
\end{table*}

Table~\ref{tab:cot_fixed} reports the accuracy and single-query latency of fixed-length and adaptive CoT inference. Increasing the fixed generation budget yields inconsistent accuracy gains. For instance, scaling the budget from 32 to 64 tokens actually reduces the macro-average accuracy from 48.06\% to 46.62\%. Further extending to 128 and 256 tokens provides no meaningful improvement, reaching only 47.60\% and 47.84\%, respectively, while inflating the latency to 768.99 ms and 1504.64 ms. This echoes the diminishing returns observed in the depth setting. In contrast, adaptive stopping ($\lambda=0.25$) achieves the highest accuracy (49.66\%) among all configurations on the macro average, outperforming even the most expensive 256-token baseline by 1.82 percentage points, while operating at a fraction of the latency (337.32 ms vs. 1504.64 ms). Compared to fixed 64-token inference, adaptive stopping achieves higher accuracy on all seven benchmarks while simultaneously reducing latency, yielding a 3.04-percentage-point macro-average accuracy gain and a 26.73\% latency reduction averaged across the benchmark-specific relative reductions. Furthermore, compared to the 32-token baseline, it improves accuracy on six benchmarks with a 1.60-percentage-point average gain, albeit at the cost of more inference time.

These results indicate that although network depth and generation length represent different computational processes, they face a similar allocation problem: additional computation does not guarantee better predictions, and dynamically deciding when to stop based on the current answer's correctness can improve the accuracy--latency trade-off in both forms.
\subsection{Input-dependent Computation Allocation}

The above experiments demonstrate that adaptive stopping can improve the accuracy--latency trade-off under fixed computational budgets. A natural exit mechanism indeed appears more reasonable than fixed layers. However, a critical question arises: \textit{Does the efficiency gain stem from effectively allocating computational resources to different inputs, or merely from the budget distribution itself?} To answer this, we construct an input-agnostic random allocation baseline under both Depth and CoT settings, with task-level relative latency differences controlled within 0.90\% and 0.16\%, respectively.

As shown in Table~\ref{tab:random_allocation}, in the Depth setting, adaptive stopping outperforms random allocation on all seven benchmarks, with accuracy gains ranging from 1.75 to 3.49 percentage points (an average gain of 3.01 pp), and all 21 task--seed combinations showing positive gains. In the CoT setting, adaptive stopping achieves higher accuracy on six of the seven benchmarks, with an average gain of 1.76 pp. These results demonstrate that, even with the exact same budget distribution, dynamically selecting exit points based on individual inputs yields higher accuracy than random assignment.

\begin{figure}[!t]
    \centering
    \includegraphics[width=\textwidth]{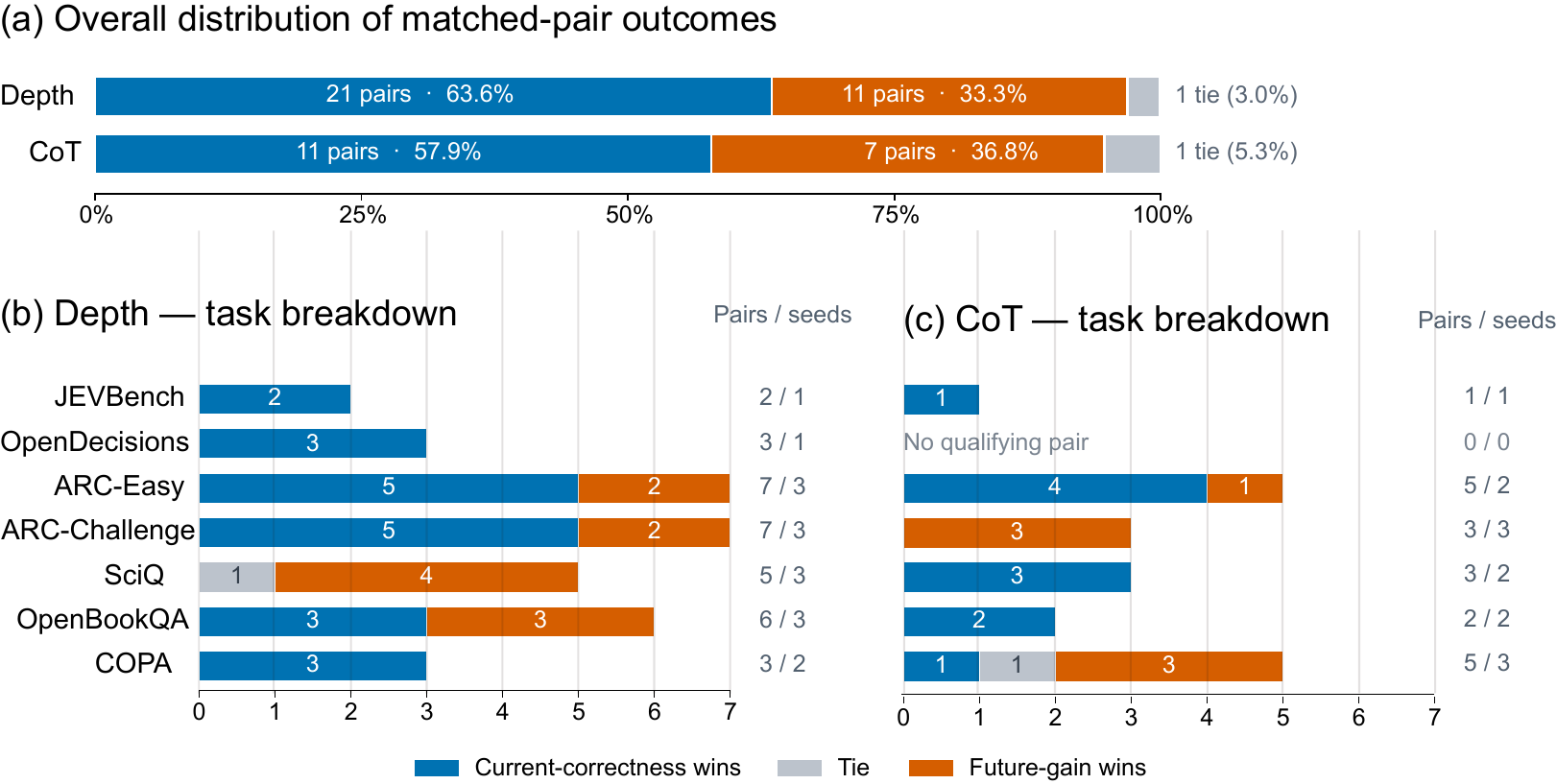}
    \caption{Latency-matched comparison of current-correctness (CC) and policy-conditioned future-gain (FG) supervision. Policy pairs are included when their measured single-query latencies differ by no more than 2\% under the symmetric relative difference criterion. (a) Overall distribution of matched-pair outcomes, categorized as CC wins, FG wins, or ties based on predictive accuracy. (b) Task-level breakdown in the Depth setting. (c) Task-level breakdown in the CoT setting. The annotations in (b) and (c) report the number of matched policy pairs and the number of task--seed groups containing at least one qualifying pair, respectively.}
    \label{fig3}
\end{figure}

\subsection{Comparison of Supervision Objectives}
The aforementioned experiments reveal that the performance gains of adaptive stopping stem not only from budget variation but also from how exit points are selected for different inputs. This makes the supervision signal underlying the stopping decision a critical factor. We use current answer correctness as the supervision target; however, correctness alone does not fully reflect the value of continued computation: an incorrect answer might be corrected downstream, or a correct answer might be degraded. A more direct approach would theoretically be to predict the change in correctness resulting from continued computation.

To investigate this, we compare Current-Correctness (CC) supervision and Policy-Conditioned Future-Gain (FG) supervision under matched latency. Because CC and FG require separate threshold calibration and label reconstruction, strictly matching their latency to a sub-1\% margin would significantly reduce the number of comparable pairs. Thus, we relax the symmetric relative latency difference bound to 2\%. 

Figure~\ref{fig3} summarizes the latency-matched pairwise outcomes. The results provide a clear answer to our central question: despite FG being explicitly designed to capture the potential value of future computation, CC supervision generally yields more favorable stopping decisions. In the overall distribution (Figure~\ref{fig3}a), CC achieves a decisive win rate over FG in both the Depth (63.6\% vs. 33.3\%) and CoT (57.9\% vs. 36.8\%) settings. The task-level breakdowns further confirm this trend, showing that CC's advantage is not driven by a single outlier but is broadly consistent across most benchmarks (Figure~\ref{fig3}b, c).

\subsection{Analysis of Stopping Behavior}

To further understand why FG supervision does not consistently improve stopping performance, we examine the distribution of FG labels, the ability of different scoring functions to identify downstream correction opportunities, and the resulting stopping behavior. First, FG labels exhibit a marked class imbalance. In the Depth and CoT settings, samples with unchanged correctness account for approximately 82\% and 73\% of the training records, respectively. The FG predictor assigns this category to approximately 94\% and 92\% of samples, respectively, indicating a strong majority-class tendency. However, class imbalance alone does not establish the cause of the observed policy performance, since stopping decisions are based on continuous prediction scores rather than predicted classes.

\begin{table}[t]
\centering
\small
\caption{AUROC is evaluated exclusively on instances with incorrect current predictions to assess the ranking of downstream correction opportunities. The scores are reported at the primary settings (\(\lambda=0.1\) for Depth and \(\lambda=0.25\) for CoT). The best result for each setting is highlighted in bold.}
\label{tab:repair_auroc}
\renewcommand{\arraystretch}{1.18}

\begin{tabular*}{\columnwidth}
{@{\extracolsep{\fill}}lcc@{}}
\toprule
\textbf{Scoring function}
& \textbf{Depth} $\uparrow$
& \textbf{CoT} $\uparrow$ \\
\midrule
CC: Current-error probability
& 0.672
& 0.630 \\

RPS: Repair-probability score
& \textbf{0.681}
& \textbf{0.649} \\

FG: Net-gain score
& 0.531
& 0.568 \\
\bottomrule
\end{tabular*}

\vspace{3pt}

\end{table}

\begin{table*}[t]
\centering
\caption{Latency-matched pairwise comparisons of current-correctness (CC), future-gain (FG), and repair-probability scoring (RPS) policies across Depth and CoT settings. ``Completed'' denotes the number of completed task--seed groups; ``Matched'' denotes the number of groups containing at least one latency-matched policy pair; ``Pairs'' denotes the total number of matched policy pairs. Wins, losses, and ties are counted in favor of the left-hand method. Policy pairs are included only if their measured single-query latencies differ by no more than 2\%.}
\label{tab:fg_policy_comparison}
\small
\setlength{\tabcolsep}{5pt}
\renewcommand{\arraystretch}{1.2}

\begin{tabular*}{\textwidth}
{@{\extracolsep{\fill}}p{0.30\textwidth}c*{6}{c}@{}}
\toprule
\textbf{Comparison}
& \textbf{Setting}
& \multicolumn{2}{c}{\textbf{Coverage}}
& \multicolumn{4}{c}{\textbf{Matched-pair outcomes}} \\
\cmidrule(lr){3-4}
\cmidrule(lr){5-8}
&
& \textbf{Completed}
& \textbf{Matched}
& \textbf{Pairs}
& \textbf{Wins}
& \textbf{Losses}
& \textbf{Ties} \\
\midrule

\multirow{2}{*}{CC vs. FG}
& Depth & 21/21 & 16 & 33 & \textbf{21} & 11 & 1 \\
& CoT   & 21/21 & 13 & 19 & \textbf{11} & 7 & 1 \\
\midrule

\multirow{2}{*}{FG vs. RPS}
& Depth & 21/21 & 13 & 26 &  9 &\textbf{15} & 2 \\
& CoT   & 21/21  & 14  & 24 & \textbf{10}  & 5 & 9 \\
\midrule

\multirow{2}{*}{CC vs. RPS}
& Depth & 21/21 & 11 & 11 & \textbf{7} & 4 & 0 \\
& CoT   & 21/21 & 3   &  3  & \textbf{2} &  1 &  0 \\

\bottomrule
\end{tabular*}

\vspace{3pt}
\end{table*}
We next investigate whether FG can effectively identify opportunities for downstream error correction. As shown in Table~\ref{tab:repair_auroc}, the FG repair probability achieves AUROCs of 0.681 and 0.649 in the Depth and CoT settings, respectively, slightly exceeding the corresponding CC current-error probabilities of 0.672 and 0.630. In contrast, the FG net-gain score achieves substantially lower AUROCs of 0.531 and 0.568, respectively. These results suggest that the repair probability provides a more effective ranking of downstream correction opportunities than the net-gain score. However, this advantage in ranking does not directly translate into better stopping performance. In the primary latency-matched comparison (Table~\ref{tab:fg_policy_comparison}), CC outperforms the original FG net-gain policy in both settings, achieving 21 wins, 11 losses, and 1 tie across 33 matched pairs in Depth, and 11 wins, 7 losses, and 1 tie across 19 matched pairs in CoT.

Motivated by the difference between the ranking performance of the two FG scores, we further investigated whether replacing the net-gain score with the repair probability could improve the resulting stopping policy. Specifically, we retained the trained three-class FG predictor and its parameters, replaced the net-gain score with the predicted repair probability alone, and recalibrated the stopping thresholds on V900 without retraining. We refer to this modified strategy as repair-probability scoring (RPS). As shown in Table~\ref{tab:fg_policy_comparison}, RPS improves upon the original FG policy in the Depth setting, achieving 15 wins, 9 losses, and 2 ties across 26 latency-matched policy pairs. However, this improvement does not generalize to CoT, where RPS achieves 5 wins, 10 losses, and 9 ties across 24 matched pairs. Thus, although the repair probability improves the original FG scoring strategy in Depth, its effectiveness depends on the computational setting.

We further compare RPS with the original CC operating points, using $\lambda=0.1$ for Depth and $\lambda=0.25$ for CoT, to determine whether this modification can close the performance gap. In Depth, 11 of the 21 evaluated task--seed groups yield qualifying latency-matched pairs, across which RPS achieves 4 wins and 7 losses, with no ties. In CoT, only 3 of the 21 task--seed groups yield qualifying pairs, with RPS achieving 1 win and 2 losses. Therefore, the modified FG policy does not establish an advantage over CC in Depth, while the limited coverage in CoT does not support a reliable conclusion. These comparisons indicate that improving the ranking of correction opportunities is not sufficient to ensure that the resulting stopping policy outperforms current-correctness supervision.

The actual stopping behavior further illustrates the trade-off between correction opportunities and degradation risks. In the CoT setting, as $\lambda$ increases from 0.1 to 0.4, the proportion of reachable correction opportunities retained by the backward policy decreases from approximately 40\% to 21\%, while approximately 88\% of potential degradation opportunities are prevented. This indicates that the policy becomes more conservative as the computational cost is more heavily penalized, retaining fewer potential correction opportunities while continuing to prevent most potential answer degradations. The high prevalence of unchanged cases may also make it difficult to distinguish useful correction opportunities from cases in which further computation does not change correctness, although the present results do not establish class imbalance as the direct cause of this difficulty.

Taken together, these findings reveal a distinction between identifying opportunities for future error correction and converting such predictions into effective stopping decisions. Although FG repair probability provides a better ranking of correction opportunities than the net-gain score, replacing the latter with the former does not consistently improve stopping performance across computational settings. Moreover, the modified FG policy does not establish an advantage over CC in the Depth comparison. These results suggest that explicitly predicting the potential benefits of continued computation does not necessarily lead to a more effective adaptive stopping policy.

\section{Conclusion}

We present a unified adaptive stopping framework that dynamically allocates computation across network depth for direct-answering tasks and generation length for chain-of-thought reasoning. By training a lightweight predictor to estimate the correctness of current candidate answers, our method enables adaptive computation without the need to explicitly model the potential gains of future steps. Evaluations across seven benchmarks demonstrate favorable accuracy--latency trade-offs in both settings. Compared to fixed 16-layer inference, our method reduces single-query latency by 8.41\% while improving accuracy by 0.76 percentage points. Compared to fixed 64-token generation, it improves accuracy by 3.04 percentage points while reducing latency by 26.73\%. 

In addition to the method itself, we investigate whether explicitly predicting future computational gains leads to better stopping decisions. Our controlled comparisons show that current-correctness supervision generally outperforms future-gain supervision under matched latency. Further analysis reveals that identifying potential correction opportunities does not automatically translate into a superior stopping policy. These results suggest that effective adaptive computation can be achieved by estimating current-answer correctness alone, without requiring explicit predictions of future gains.

\bibliographystyle{unsrt}  
\bibliography{references}

\end{document}